\documentclass[12pt]{article}
\usepackage{natbib}
\newcommand{\keywords}[1]{\textbf{Keywords:} #1}
\usepackage{algorithm,color}
\usepackage{algorithmic}
\usepackage{subcaption}
\usepackage{graphicx}
\usepackage{amsmath}
\usepackage{amsthm}
\usepackage{amssymb}
\usepackage{multirow}
\usepackage{bm}
\usepackage{booktabs}
\usepackage{tabularx}
\usepackage{mathrsfs}
\usepackage{fullpage}
\usepackage{setspace}
\usepackage{needspace}
\usepackage{hyperref}
\usepackage[english]{babel}
\newtheorem{assumption}{Assumption}
\newtheorem{theorem}{Theorem}
\newtheorem{proposition}{Proposition}

\hypersetup{pdftitle={Network Autoregression with Dynamic Connection Probabilities},pdfauthor={Jingnan Zhang, Bo Zhang, Xueqin Wang}}

\begin{document}

\title{Network Autoregression with Dynamic Connection Probabilities}

\author{
	Jingnan Zhang$^\dag$, Bo Zhang$^\dag$, Xueqin Wang$^\dag$ \\ [10pt]
	$^\dag$ Faculty of Business for Science \& Technology, School of Management \\University of Science and Technology of China\\
}
\date{}
\maketitle

\singlespacing
\begin{abstract}
Modeling how evolving network connections influence dynamic node-level responses is an important statistical problem. Network autoregressive models relate a node's response to its own past and those of its neighbors. However, normalizing binary adjacency entries assigns equal weights to a node's observed neighbors, regardless of connection strength, and does not itself model the random fluctuations in observed connections. We propose a dynamic network autoregressive model that uses normalized conditional connection probabilities to construct the network-response term. A latent space model specifies edge formation and dissolution through separate node effects and latent positions. A two-step procedure estimates the network parameters by conditional likelihood and then estimates the regression parameters by plug-in least squares. Under suitable conditions, we establish convergence of the network estimation algorithm and average and maximum-node error bounds for its output, allowing sparse connections and increasing node heterogeneity. We further prove consistency and joint asymptotic normality of the regression estimator, which attains the classical root-$NT$ rate under suitable growth conditions. Simulation studies and analyses of nationwide and Virginia mobility networks with reported COVID-19 cases evaluate the proposed method’s performance in estimation, prediction and inference.
\end{abstract}

\medskip
\newpage
\singlespacing
\section{Introduction}
\label{sec:introduction}

Many applications involve networks observed over time together with responses and covariates measured at their nodes. A node's response may be associated with its own history, its observed characteristics and the past responses of connected nodes. Meanwhile, connections can form, persist or disappear, changing the network structure through which node responses are related. These data call for statistical methods that relate response dynamics to the evolution of the network.

The county-level COVID-19 data studied in this paper provide one example. Weekly mobility records describe travel between counties \citep{kang2020multiscale}, while reported new cases measure local disease incidence. Travel between counties may contribute to the spread of infection \citep{badr2020association,chang2021mobility}, so recent case counts in connected counties may help explain a county’s current case incidence. In financial markets, common fund holdings define links among stocks, and these links change over time as fund holdings change. Stocks held by the same mutual fund may share similar industry exposures or other characteristics, so their returns may be correlated \citep{anton2014connected}. Across these settings, the statistical question is how to model changing network connections and incorporate their influence into a dynamic regression model for node-level responses.

Network autoregression provides a parsimonious approach to describe how a node’s current response depends on its own past responses and those of its neighbors. The model of \citet{zhu2017network} combines a node's own lagged response, its neighbors' lagged responses and observed covariates. For a fixed adjacency matrix $\bm A=(a_{ij})_{i,j=1}^n$, the network-response term is $\eta_0\sum_{j\ne i}R_{ij}y_{t-1,j}$ with $R_{ij}=\frac{a_{ij}}{\sum_{k\ne i}a_{ik}}$, where $R_{ij}=0$ if node $i$ has no neighbors. Extensions accommodate conditional quantile dynamics, group-specific coefficients and higher-order network neighbors \citep{zhu2019quantile,zhu2020grouped,zhu2023simultaneous,knight2020gnar}. Despite their usefulness, specifications based on normalized binary adjacency entries leave two issues when connections are stochastic and change over time.

The first issue concerns the differing contributions of neighboring responses. Degree normalization assigns the same coefficient to every observed neighbor of a given node, regardless of the strength of the connection. In the mobility example, stronger travel connections between counties may lead to stronger effects on local case incidence, so network weights should reflect differences in connection strength. The second issue is that observed network connections are often subject to random fluctuations, yet allowing the network structure to vary over time does not itself provide a probabilistic model for these fluctuations. Various models have been developed for the stochastic evolution of networks, including temporal exponential-family models \citep{hanneke2010discrete,krivitsky2014separable}, autoregressive edge-transition models \citep{jiang2023autoregressive,jiang2025twoway,chang2026dependent}, and models with evolving communities or latent positions \citep{xing2010state,xu2014dynamic,matias2017statistical,durante2014dynamic,sewell2015latent,zhao2024structured}. However, these network models alone specify neither how conditional connection probabilities enter response regression nor how estimating these probabilities affects regression inference. Although the community network autoregressive model of \citet{chen2023community} and the embedding network autoregressive model of \citet{chang2026embedding} combine probabilistic network models with models for  dynamic node-level response, they assume that the network remains fixed over time.

In this paper, we propose a dynamic network autoregressive model to address these issues. We apply a latent space model \citep{hoff2002latent,hoff2005bilinear,ma2020universal} separately to edge formation and dissolution. Node-specific effects describe overall transition propensities, while latent positions describe pair-specific affinities \citep{krivitsky2009representing}. These parameters remain constant over time, but the conditional connection probabilities depend on the preceding network. Row-normalizing these probabilities gives the weight matrix $\bm W_t$, and the response model uses $\bm W_t\bm Y_{t-1}$ together with observed covariates and the own-response lag. This construction gives different contributions to pairs with different conditional connection probabilities and explicitly models randomness in network evolution. We first estimate the network parameters by conditional likelihood and then fit the response model by plug-in least squares. Our theoretical analysis quantifies how network estimation error propagates through row normalization into the regression estimator under temporal dependence. Simulation studies under different scenarios and analyses of nationwide and Virginia mobility networks evaluate the proposed method’s estimation accuracy, predictive performance and statistical inference.

The main contributions are threefold. First, we develop a response model that uses probabilities from separate formation and dissolution mechanisms to describe network dependence over time. The proposed network model develops the autoregressive network framework of \citet{jiang2023autoregressive,jiang2025twoway} by incorporating latent positions into the formation and dissolution mechanisms, and may be of independent interest for modeling dynamic networks. Second, we develop a network estimation algorithm with a data-driven spectral initialization and establish its convergence under suitable conditions. Its output attains average and maximum-node parameter-error bounds that allow sparsity and increasing node heterogeneity. These bounds account for the information in both transition mechanisms. Third, we establish consistency and joint asymptotic normality of the plug-in regression estimator, with a consistently estimable covariance matrix. Under suitable growth conditions, the estimator attains the classical root-$NT$ rate. 

The remainder of this paper is organized as follows. Section~\ref{sec:model} presents the model. Section~\ref{sec:computing} describes the two-step estimation procedure. Section~\ref{sec:theory} establishes network recovery and regression inference results. Sections~\ref{sec:simulation} and~\ref{sec:empirical} report simulation studies and the mobility-network analysis, respectively. Section~\ref{sec:summary} summarizes the findings and discusses future research. Proofs are provided in the Supplementary Material.

\paragraph{Notation.}
For a positive integer $m$, let $[m]=\{1,\ldots,m\}$; $\bm1_m$ and $\bm I_m$ denote the all-ones vector and identity matrix. Let $\mathbb O(r)=\{\bm Q\in\mathbb R^{r\times r}:\bm Q^\top\bm Q=\bm I_r\}$ denote the set of $r\times r$ orthogonal matrices. For vectors, $\|\cdot\|_2$ and $\|\cdot\|_\infty$ denote the Euclidean and maximum norms. For matrices, $\|\cdot\|_{\mathrm F}$, $\|\cdot\|_{\mathrm{op}}$, $\|\cdot\|_1$, and $\|\cdot\|_\infty$ denote the Frobenius, spectral, maximum absolute column-sum, and maximum absolute row-sum norms. We also write $\|\bm B\|_{\max}=\max_{i,j}|B_{ij}|$ and $\|\bm B\|_{2\to\infty}=\max_i\|\bm B_{i\cdot}\|_2$, where $\bm B_{i\cdot}$ denotes the $i$th row of $\bm B$. Write $\langle\bm B,\bm C\rangle_{\mathrm F}=\operatorname{tr}(\bm B^\top\bm C)$, and let $\operatorname{diag}(\bm x)$ be the diagonal matrix with diagonal $\bm x$. The notation $\operatorname{blockdiag}(\bm B_1,\ldots,\bm B_m)$ denotes the block diagonal matrix with diagonal blocks $\bm B_1,\ldots,\bm B_m$. For symmetric matrices, $\bm B\preceq\bm C$ means $\bm C-\bm B$ is positive semidefinite, and $\lambda_{\min}(\bm B)$ is its smallest eigenvalue. We use $\lesssim$, $\asymp$, and $\gg$ for inequality up to a constant, two-sided comparability, and a diverging ratio; $O_p$, $o_p$, $\xrightarrow{p}$, and $\xrightarrow{d}$ have their usual meanings. For random elements $X_1,\ldots,X_m$, $\sigma(X_1,\ldots,X_m)$ denotes the $\sigma$-field they generate. For any $x\in\mathbb{R}$ and $p\in(0,1)$, let $\sigma(x)=(1+e^{-x})^{-1}$ and $\operatorname{logit}(p)=\log\{p/(1-p)\}$. Constants $c,C>0$ may vary and are independent of $N,T$.

\section{Dynamic network autoregressive model}
\label{sec:model}

Let $\mathcal G_t$ be an undirected network on $N$ nodes at time $t$, with adjacency matrix $\bm A_t=(a_{t,ij})_{i,j\in[N]}$. We observe $\{\bm A_t\}_{t=0}^T$, where $a_{t,ij}=a_{t,ji}\in\{0,1\}$ for $i\ne j$ and $a_{t,ii}=0$. We also observe deterministic node covariates $\bm X_t=(\bm x_{t,1},\ldots,\bm x_{t,N})^\top\in\mathbb R^{N\times p}$ and responses $\bm Y_t=(y_{t,1},\ldots,y_{t,N})^\top$. Conditional on $\bm A_{t-1}$, the edges $a_{t,ij}$, $i<j$, are independent. For each dyad, we specify the first-order Markov transitions by
\begin{equation}
\label{Model: DN}
\begin{aligned}
f_{ij}
&=\Pr(a_{t,ij}=1\mid a_{t-1,ij}=0)
=\sigma(a_i+a_j+\bm u_i^\top\bm u_j),\\
d_{ij}
&=\Pr(a_{t,ij}=0\mid a_{t-1,ij}=1)
=\sigma(b_i+b_j+\bm v_i^\top\bm v_j).
\end{aligned}
\end{equation}
In model \eqref{Model: DN}, we assign two scalar effects $a_i,b_i\in\mathbb R$ and two latent positions $\bm u_i,\bm v_i\in\mathbb R^r$ for each node $i\in[N]$. All node effects and latent positions are constant over time and network dynamics arise from the transitions between the two edge states. The scalar $a_i$ describes the overall formation propensity of node $i$, whereas $\bm u_i^\top\bm u_j$ describes its pair-specific formation affinity. Similarly, $b_i$ and $\bm v_i^\top\bm v_j$ determine dissolution. Let $\bm a=(a_1,\dots,a_N)^\top$, $\bm b=(b_1,\dots,b_N)^\top$, $\bm U=(\bm u_1,\dots,\bm u_N)^\top$ and $\bm V=(\bm v_1,\dots,\bm v_N)^\top$.

This specification applies a latent space model \citep{hoff2002latent,handcock2007clustering,ma2020universal,li2023latent} to each transition mechanism. Similar first-order Markov network process models have been studied in literature \citep{jiang2023autoregressive,jiang2025twoway}. Setting the latent positions to zero gives additive, $\beta$-type transition logits \citep{chatterjee2011degree}. This is still distinct from the two-way heterogeneity model of \citet{jiang2025twoway}, whose transition probabilities have a different normalization. 

For $i\ne j$, let $\bar p_{t,ij}(\bm\theta)=(1-a_{t-1,ij})f_{ij}+a_{t-1,ij}(1-d_{ij})$, and set $\bar p_{t,ii}(\bm\theta)=0$, where $\bm\theta=(\bm a, \bm b, \bm U, \bm V)$ denotes all network parameters. Conditional on the network history, $\bar p_{t,ij}(\bm\theta)$ is the probability of an edge at time $t$. Define $\bar{\bm P}_t=(\bar p_{t,ij})_{i,j\in[N]}$ and its row-normalized matrix $\bm W_t=\bm D_t^{-1}\bar{\bm P}_t$, where $\bm D_t=\operatorname{diag}(\bar d_{t,1},\ldots,\bar d_{t,N})$ with $\bar d_{t,i}=\sum_{j\ne i}\bar p_{t,ij}$. The matrix $\bm W_t$ depends on $\bm A_{t-1}$ and is measurable with respect to $\mathcal F_{t-1}^A=\sigma(\bm A_0,\ldots,\bm A_{t-1})$. Then we consider a dynamic network autoregressive model as follows:
\begin{equation}
\label{Model: DNAR}
y_{t,i}=\mu+\bm x_{t,i}^\top\bm\gamma
+\eta_0\sum_{j\ne i}W_{t,ij}y_{t-1,j}
+\eta_1y_{t-1,i}+\epsilon_{t,i},
\end{equation}
where $\bm \gamma\in\mathbb R^p$ and $\mu, \eta_0,\eta_1\in \mathbb{R}$. For each $t\in[T]$ and $i\in[N]$, let $\mathbb E(\epsilon_{t,i})=0$ and $\text{Var}(\epsilon_{t,i})=\sigma_\epsilon^2$. Compared with network vector autoregression based on realized adjacency weights \citep{zhu2017network}, \eqref{Model: DNAR} uses the probabilities of connections that may form or persist at the current time. Network connections are often stochastic, and constructing $\bm W_t$ from their conditional probabilities incorporates this randomness into the response model. Moreover, $W_{t,ij}=\bar p_{t,ij}/\sum_{k\ne i}\bar p_{t,ik}$ allows different relative strengths of neighbor influence: for a given node $i$ and time $t$, neighbors with higher conditional connection probabilities receive larger $W_{t,ij}$. Thus, nodes with higher conditional connection probabilities contribute more to the network term in the response model. We use this model to describe temporal associations among node-level responses through an evolving network and to predict future responses. These associations do not, by themselves, identify causal peer effects.

\subsection{Model identifiability}
\label{sec:identifiability}

Note that model \eqref{Model: DN} is not identifiable with respect to model parameters $(\bm a,\bm b,\bm U,\bm V)$. Specifically, for $\bar{\bm u}=N^{-1}\sum_i\bm u_i$, let $\bm u_i^c=\bm u_i-\bar{\bm u}$ and $a_i^c=a_i+\bm u_i^\top\bar{\bm u}-\tfrac12\|\bar{\bm u}\|_2^2$. Then, $a_i^c+a_j^c+(\bm u_i^c)^\top\bm u_j^c=a_i+a_j+\bm u_i^\top\bm u_j$. Similar treatments can be used for $\bm V$ and $\bm b$. Therefore, we use the following parameter space for model \eqref{Model: DN}
\begin{equation}
	\label{Def: parameter space}
	\Theta=\{\bm\theta=(\bm a,\bm b,\bm U,\bm V):
	\bm a,\bm b\in\mathbb R^N,\ \bm U,\bm V\in\mathbb R^{N\times r},
	\ \bm1_N^\top\bm U=\bm1_N^\top\bm V=\bm0^\top\}.
\end{equation}
The centering constraints in \eqref{Def: parameter space} remove the translation ambiguity. For $N>2(r+2)$, Proposition~1 of \citet{tian2026bridging}, applied separately to the formation and dissolution mechanisms, establishes generic identifiability from the off-diagonal logits: in each unconstrained mechanism parameter space, there exists a set of zero Lebesgue measure such that any two parameter pairs outside this set yielding the same off-diagonal logits differ only by a translation and an orthogonal transformation. After centering these representatives, the translation vanishes, so $\bm a$ and $\bm b$ are uniquely determined, while $\bm U$ and $\bm V$ are determined up to separate orthogonal transformations.

\subsection{Network stationarity and response stability}
\label{sec:stationarity}

For each $i<j$, the edge process in \eqref{Model: DN} has transition matrix
\[
\begin{pmatrix}
1-f_{ij}&f_{ij}\\
d_{ij}&1-d_{ij}
\end{pmatrix},
\]
with states ordered as $0,1$. Since $0<f_{ij},d_{ij}<1$, this chain is irreducible and aperiodic, with unique stationary distribution $\operatorname{Bernoulli}(\pi_{ij})$, where $\pi_{ij}=f_{ij}/(f_{ij}+d_{ij})$. We assume independent initial edges $a_{0,ij}\sim\operatorname{Bernoulli}(\pi_{ij})$, $i<j$, so that the network process is stationary. 

In contrast, we do not require the response process in \eqref{Model: DNAR} to be stationary. We generate it from a given uniformly bounded deterministic $\bm Y_0$ and allow uniformly bounded deterministic covariates to vary over time. Instead, we impose a stability condition that $|\eta_0|+|\eta_1|\leq1-c$ for a fixed $c>0$. Further discussion of network stationarity and response stability is provided in Section~\ref{sec:theory}.

\section{Computing algorithm}
\label{sec:computing}

We estimate the model in two steps. First, a gradient method with a spectral initializer estimates the network parameters $\bm\theta=(\bm a,\bm b,\bm U,\bm V)$ by conditional likelihood. Second, least squares estimates $\bm\beta=(\mu,\bm\gamma^\top,\eta_0,\eta_1)^\top$ using the fitted connection probabilities. Algorithms \ref{alg:safeguarded-network} and \ref{alg:regression} summarize these two steps. 

\subsection{Estimation of the dynamic network parameters}
\label{sec:network-estimation}

Let $\xi^f_{ij}=a_i+a_j+\bm u_i^\top\bm u_j$,
$\xi^d_{ij}=b_i+b_j+\bm v_i^\top\bm v_j$, and
$\psi(x)=\log(1+e^x)$. For $i<j$, define
\begin{equation}
\label{eq:transition-counts}
\begin{aligned}
N^f_{ij}&=\sum_{t=1}^T(1-a_{t-1,ij}),&
C^f_{ij}&=\sum_{t=1}^T(1-a_{t-1,ij})a_{t,ij},\\
N^d_{ij}&=\sum_{t=1}^Ta_{t-1,ij},&
C^d_{ij}&=\sum_{t=1}^Ta_{t-1,ij}(1-a_{t,ij}).
\end{aligned}
\end{equation}
Conditional on $\bm A_0$, the negative log-likelihood is
\begin{equation}
\label{Obj: DN}
\begin{aligned}
L_0(\bm\theta)=L_f(\bm a,\bm U)+L_d(\bm b,\bm V),
\end{aligned}
\end{equation}
where $L_m=\sum_{i<j}\{N^m_{ij}\psi(\xi^m_{ij})-C^m_{ij}\xi^m_{ij}\},\ m\in\{f,d\}$.  We construct a centered initial value $\bm\theta^{(0)}$ from the smoothed
transition logits $\widetilde\Xi^m_{ij}=\log\frac{C^m_{ij}+1/2}{N^m_{ij}-C^m_{ij}+1/2},\ m\in\{f,d\}$.
For each mechanism, an additive least-squares fit estimates the node effects; the leading $r$ positive spectral components of the centered residual matrix estimate the latent positions. Equations~\textup{(\ref*{alginit:additive-ols})}--\textup{(\ref*{eq:alg-spectral})} in the Supplementary Material give the construction. 

Write $\bm\theta_i=(a_i,b_i,\bm u_i^\top,\bm v_i^\top)^\top$, $\|\bm\theta\|^2=\sum_i\|\bm\theta_i\|_2^2$ and $\|\bm\theta\|_{2,\infty}=\max_i\|\bm\theta_i\|_2$. To fix the latent orientations, restrict the updates to
\begin{equation}
\label{eq:alg-slice}
\mathcal H_0=\{\bm\theta\in\Theta:
(\bm U^{(0)})^\top\bm U\text{ and }(\bm V^{(0)})^\top\bm V
\text{ are symmetric}\}.
\end{equation}
Then, $\mathcal H_0$ restrict the latent orientations relative to the initial values. Let $P_0=P_{\mathcal H_0}$ be orthogonal projection with respect to the norm defined above.  Let $\widetilde s,\widetilde K>0$ be the information estimates in \textup{(\ref*{eq:alg-scales})}, and let $L_{NT}=\log(NT)$. Define
\begin{equation}
\label{eq:alg-radius}
\widetilde\delta=\sqrt{\frac{L_{NT}}{T\widetilde s}}+\frac1N,
\qquad \rho=\sqrt{\frac{\widetilde\delta}{\widetilde K}},
\end{equation}
\begin{equation}
\label{eq:alg-protection}
\mathcal C(R)=\{\bm\theta\in\mathcal H_0:
\|\bm\theta-\bm\theta^{(0)}\|_{2,\infty}\leq R\},\qquad
\mathcal C_+=\mathcal C(256\rho).
\end{equation}
Let $c_{NT}=NT\widetilde s\widetilde K$. We normalize the negative log-likelihood and project its gradient onto $\mathcal H_0$, defining $F(\bm\theta)=L_0(\bm\theta)/c_{NT}$ and $\bm G(\bm\theta)=P_0\nabla F(\bm\theta)$.

With $R=\rho$ initially, use $\bm d_k$ in \textup{(\ref*{eq:alg-fisher-direction})} and Armijo backtracking within $\mathcal C(R)$. Before each update, double $R$ if $\|\bm\theta^{(k)}-\bm\theta^{(0)}\|_{2,\infty}\geq0.95R$, at most eight times. After eight doublings, the next such event switches permanently to projected-gradient updates on $\mathcal C_+$. The line searches before and after the switch are specified in \textup{(\ref*{eq:alg-ray})}--\textup{(\ref*{eq:alg-armijo})} and \textup{(\ref*{eq:alg-backtracking})}, respectively.

We stop at the first feasible iterate satisfying
\begin{equation}
\label{eq:alg-tolerance}
\|\bm G(\bm\theta^{(k)})\|\leq\frac{\tau_{NT}}{\widetilde K},
\qquad \tau_{NT}=\frac1{\sqrt{NT}L_{NT}}.
\end{equation}
Allow at most $B_{NT}$ iterations and $J_{NT}$ backtracking trials per iteration, where
\par\pagebreak[3]
\begin{equation}
\label{eq:alg-budgets}
B_{NT}=\lceil\widetilde K L_{NT}^2\rceil,\qquad
J_{NT}=\lceil L_{NT}\rceil.
\end{equation}
We summarize the procedure in Algorithm~\ref{alg:network}, with further details provided in Section
II of the Supplementary Material.

\begin{algorithm}[htbp]
\caption{Estimation of the dynamic network parameters}
\label{alg:safeguarded-network}
\label{alg:network}
\begin{algorithmic}[1]
\STATE \textbf{Input:} the counts in \eqref{eq:transition-counts} and rank $r$.
\STATE Compute $\bm\theta^{(0)},\widetilde s,\widetilde K$ by
\textup{(\ref*{eq:alg-spectral})}--\textup{(\ref*{eq:alg-scales})}, and
$\rho,B_{NT},J_{NT}$ by \eqref{eq:alg-radius} and \eqref{eq:alg-budgets}.
\STATE Set $R=\rho$ and $e=0$.
\FOR{$k=0,\ldots,B_{NT}$}
\IF{\eqref{eq:alg-tolerance} holds \OR $k=B_{NT}$}
\STATE \textbf{break}.
\ENDIF
\IF{$e\leq8$ \AND $\|\bm\theta^{(k)}-\bm\theta^{(0)}\|_{2,\infty}\geq0.95R$}
\STATE $e\leftarrow e+1$, $R\leftarrow2^{\min\{e,8\}}\rho$.
\ENDIF
\IF{$e\leq8$}
\STATE Compute $\bm d_k$ and $\alpha_{k,0}$ by
\textup{(\ref*{eq:alg-fisher-direction})}--\textup{(\ref*{eq:alg-ray})}.
\STATE Find the first trial $\bm y=\bm\theta^{(k)}+\alpha_{k,0}2^{-j}\bm d_k$
satisfying \textup{(\ref*{eq:alg-armijo})}, $j=0,\ldots,J_{NT}-1$.
\ELSE
\STATE Find the first trial
$\bm y=\Pi_{\mathcal C_+}\{\bm\theta^{(k)}-2^{-j}\bm G(\bm\theta^{(k)})\}$
satisfying \textup{(\ref*{eq:alg-backtracking})}, $j=0,\ldots,J_{NT}-1$.
\ENDIF
\IF{no trial is accepted}
\STATE \textbf{break}.
\ENDIF
\STATE $\bm\theta^{(k+1)}\leftarrow\bm y$.
\ENDFOR
\STATE \textbf{Return:} $\widehat{\bm\theta}=\bm\theta^{(k)}$.
\end{algorithmic}
\end{algorithm}

\subsection{Estimation of the regression parameters}
\label{sec:regression-estimation}

Let $\widehat{\bar{\bm P}}_t=(\widehat{\bar p}_{t,ij})_{i,j\in[N]}$ with $\widehat{\bar p}_{t,ij}=(1-a_{t-1,ij})f_{ij}(\widehat{\bm\theta})+a_{t-1,ij}(1-d_{ij}(\widehat{\bm\theta}))$ for $i\ne j$, and $\widehat{\bar p}_{t,ii}=0$ for each $t\in[T]$, $i, j\in[N]$. Define $\widehat{\bm W}_t=\widehat{\bm D}_t^{-1}\widehat{\bar{\bm P}}_t$, where $\widehat{\bm D}_t=\operatorname{diag}(\widehat{\bar{\bm P}}_t\bm1_N)$. Define the estimated network-lag covariate $\widehat{\bm S}_t=\widehat{\bm W}_t\bm Y_{t-1}$. For each $t\in[T]$ and $i\in[N]$, let $\widehat{\bm z}_{t,i}=\left(1,\bm x_{t,i}^\top,\widehat S_{t,i},y_{t-1,i}\right)^\top$. Stacking these row vectors gives the design matrix $\widehat{\bm Z}\in\mathbb R^{NT\times(p+3)}$, and stacking the responses gives $\bm y=(\bm Y_1^\top,\dots,\bm Y_T^\top)^\top$. The second-step estimator is
\begin{align}
\label{Opt: regression}
\widehat{\bm\beta}
=\underset{\bm\beta\in\mathbb R^{p+3}}{\arg\min}\;
\frac{1}{NT}\|\bm y-\widehat{\bm Z}\bm\beta\|_2^2.
\end{align}
The details are summarized in the following Algorithm \ref{alg:regression}.
\begin{algorithm}[htbp]
\caption{Estimation of the regression parameters}
\label{alg:regression}
\begin{algorithmic}[1]
\STATE \textbf{Input:} $\{(\bm A_t,\bm X_t,\bm Y_t)\}_{t=1}^T$, $\bm A_0$, $\bm Y_0$, and the first-step estimates $\widehat{\bm\theta}=(\widehat{\bm a},\widehat{\bm b},\widehat{\bm U},\widehat{\bm V})$.
\FOR{$t=1,\dots,T$}
\STATE Compute $\widehat{\bar{\bm P}}_t$ and row-normalize it to obtain $\widehat{\bm W}_t=\widehat{\bm D}_t^{-1}\widehat{\bar{\bm P}}_t$.
\STATE Compute the network-lag covariate $\widehat{\bm S}_t=\widehat{\bm W}_t\bm Y_{t-1}$.
\ENDFOR
\STATE Form $\widehat{\bm z}_{t,i}=(1,\bm x_{t,i}^\top,\widehat S_{t,i},y_{t-1,i})^\top$ and stack all observations into $\widehat{\bm Z}$ and $\bm y$.
\STATE Compute $\widehat{\bm\beta}$ as in \eqref{Opt: regression}.
\STATE \textbf{Return:} $\widehat{\bm\beta}=(\widehat\mu,\widehat{\bm\gamma}^\top,\widehat\eta_0,\widehat\eta_1)^\top$.
\end{algorithmic}
\end{algorithm}

\section{Theory}
\label{sec:theory}

In this section, we study the asymptotic properties of the proposed estimators. We first establish a local likelihood estimator as an intermediate step, then prove convergence and error bounds for Algorithm~\ref{alg:safeguarded-network}. We subsequently derive consistency and asymptotic normality of its plug-in regression estimator in Algorithm \ref{alg:regression}. Let the true parameters be $\bm\theta^*=(\bm a^*, \bm b^*, \bm U^*, \bm V^*)\in\Theta$ and $\bm\beta^*=(\mu^*,\bm\gamma^{*\top},\eta_0^*,\eta_1^*)^\top$. Throughout, $N\to\infty$, $T=T_N$, and the dimensions $r$ and $p$ are fixed. 

\subsection{Dynamic network estimation}
\label{sec:first-stage-theory}

We first study the asymptotic consistency of the dynamic network estimation. For each $i\ne j$, let $f_{ij}^*=f_{ij}(\bm\theta^*)$, $d_{ij}^*=d_{ij}(\bm\theta^*)$, and let $\pi_{ij}^*$ be the stationary edge probability in Section~\ref{sec:stationarity}, evaluated at $\bm\theta^*$. Define
\begin{align*}
\omega^f_{ij}=\frac{f_{ij}^*d_{ij}^*(1-f_{ij}^*)}{f_{ij}^*+d_{ij}^*}, \quad
\omega^d_{ij}=\frac{f_{ij}^*d_{ij}^*(1-d_{ij}^*)}{f_{ij}^*+d_{ij}^*},\\
s_N=\min_{i<j,\,c\in\{f,d\}}\omega^c_{ij},\quad
K_N=\frac{\max_{i<j,\,c\in\{f,d\}}\omega^c_{ij}}{s_N}.
\end{align*}
Here, $\omega^f_{ij}$ and $\omega^d_{ij}$ are the expected second derivatives of the per-transition negative log-likelihood contributions for formation and dissolution with respect to $\xi^f_{ij}$ and $\xi^d_{ij}$, respectively, evaluated at $\bm\theta^*$ under stationarity. Thus, $s_N$ measures the minimum information per transition across dyads and mechanisms, while $K_N$ measures its relative heterogeneity. We allow $s_N$ to vanish and $K_N$ to diverge as $N$ grows. We impose the following assumption on the network process and its true latent positions.

\begin{assumption}
\label{assump:network-parameters}
The initial edges $a_{0,ij}$, $i<j$, are independent with $a_{0,ij}\sim\operatorname{Bernoulli}(\pi_{ij}^*)$. For fixed constants $c,C,c_{\mathrm{mix}}>0$, $\max_i\{\|\bm u_i^*\|_2,\|\bm v_i^*\|_2\}\leq C$, $\max_{i<j}|1-f_{ij}^*-d_{ij}^*|\leq1-c_{\mathrm{mix}}$, $\lambda_{\min}(N^{-1}\bm U^{*\top}\bm U^*)\geq c$ and $\lambda_{\min}(N^{-1}\bm V^{*\top}\bm V^*)\geq c$.
\end{assumption}

Assumption \ref{assump:network-parameters} first guarantees that the network process is stationary. It also ensures a uniform mixing of the processes and nondegenerate latent design. To interpret the mixing condition, the transition probabilities give $\mathbb E(a_{t,ij}-\pi_{ij}^*\mid a_{t-1,ij})=(1-f_{ij}^*-d_{ij}^*)(a_{t-1,ij}-\pi_{ij}^*)$. By the Markov property, $\mathbb E(a_{t,ij}-\pi_{ij}^*\mid a_{t-k,ij})=(1-f_{ij}^*-d_{ij}^*)^k(a_{t-k,ij}-\pi_{ij}^*)$. Hence, $\operatorname{Cov}(a_{t,ij},a_{t-k,ij})=\mathbb E[(a_{t-k,ij}-\pi_{ij}^*)\mathbb E(a_{t,ij}-\pi_{ij}^*\mid a_{t-k,ij})]=(1-f_{ij}^*-d_{ij}^*)^k\pi_{ij}^*(1-\pi_{ij}^*)$. Since $\operatorname{Var}(a_{t,ij})=\operatorname{Var}(a_{t-k,ij})=\pi_{ij}^*(1-\pi_{ij}^*)$, we have $\operatorname{Corr}(a_{t,ij},a_{t-k,ij})=(1-f_{ij}^*-d_{ij}^*)^k$ for $k\in [t]$. Thus the absolute autocorrelations are bounded by $(1-c_{\mathrm{mix}})^k$ uniformly over dyads. The node effects $\bm a^*$ and $\bm b^*$ may diverge to allow sparsity and heterogeneity.

\begin{proposition}
\label{prop:local-network}
Suppose Assumption \ref{assump:network-parameters} holds and
\begin{equation}
\label{eq:network-panel-growth}
\frac{K_N^2L_{NT}}{Ts_N}\longrightarrow0.
\end{equation}
\pagebreak[3]
Then, with probability tending to one, there exists a local minimizer $\widehat{\bm\theta}_{l}$ of \eqref{Obj: DN} over \eqref{Def: parameter space}, with $L_0(\widehat{\bm\theta}_{l})\leq L_0(\bm\theta^*)$. Choose its two latent orientations by orthogonal Procrustes alignment to the truth, and define $E_{l,i}^2=(\widehat a_{l,i}-a_i^*)^2+(\widehat b_{l,i}-b_i^*)^2+\|\widehat{\bm u}_{l,i}-\bm u_i^*\|_2^2+\|\widehat{\bm v}_{l,i}-\bm v_i^*\|_2^2$ for each $i\in[N]$. It holds true that
\begin{equation}
\label{eq:local-parameter-rate}
\frac1N\sum_{i=1}^N E_{l,i}^2=O_p\!\left(\frac1{NTs_N}\right),\quad
\max_i E_{l,i}^2=O_p\!\left(\frac{K_N^2+K_NL_{NT}}{NTs_N}\right).
\end{equation}
\end{proposition}

Proposition~\ref{prop:local-network} gives error bounds for a local minimizer $\widehat{\bm\theta}_l$. Condition \eqref{eq:network-panel-growth} ensures sufficient observations in both transition processes. We use this intermediate result to establish convergence and error bounds for the algorithm output $\widehat{\bm\theta}$. For $\bm Q_f,\bm Q_d\in\mathbb O(r)$, write $\bm\theta^{Q_f,Q_d}=(\bm a,\bm b,\bm U\bm Q_f,\bm V\bm Q_d)$. Define $d(\bm\theta,\bm\theta^*)=\min_{\bm Q_f,\bm Q_d\in\mathbb O(r)}
\left\{\frac1N\sum_i\|\bm\theta_i^{Q_f,Q_d}-\bm\theta_i^*\|_2^2\right\}^{1/2}$ and $d_\infty(\bm\theta,\bm\theta^*)=\min_{\bm Q_f,\bm Q_d\in\mathbb O(r)}
\max_i\|\bm\theta_i^{Q_f,Q_d}-\bm\theta_i^*\|_2$. 
Then we have the following result.

\begin{theorem}
\label{thm:network-parameters}
Suppose Assumption~\ref{assump:network-parameters}, \eqref{eq:network-panel-growth} hold and $K_N/N\to 0$. Then Algorithm~\ref{alg:safeguarded-network} satisfies \eqref{eq:alg-tolerance} with probability tending to one, and its output satisfies
\begin{equation}
\label{eq:parameter-rate}
d^2(\widehat{\bm\theta},\bm\theta^*)
=O_p\!\left(\frac1{NTs_N}\right),\qquad
d_\infty^2(\widehat{\bm\theta},\bm\theta^*)
=O_p\!\left(\frac{K_N^2+K_NL_{NT}}{NTs_N}\right).
\end{equation}
\end{theorem}

Theorem \ref{thm:network-parameters} shows that the algorithm output attains the rates established in Proposition~\ref{prop:local-network}, with the additional mild condition $K_N/N\to0$. If both formation and dissolution probabilities are uniformly bounded away from zero and one, then $s_N\asymp1$ and $K_N=O(1)$. Equation \eqref{eq:parameter-rate} then gives average squared error $O_p((NT)^{-1})$ and maximum-node squared error $O_p\{\log(NT)/(NT)\}$. These bounds are sharper than those in \citet{jiang2025twoway} by logarithmic factors.

To illustrate the sparsity and heterogeneity allowed by Theorem~\ref{thm:network-parameters}, suppose the latent positions $\bm U^*$ and $\bm V^*$ and the dissolution effects $\bm b^*$ are bounded, and let $a_i^*=-(\kappa_i/2)\log N$, where $0\leq\kappa_-\leq\kappa_i\leq\kappa_+$ for each $i\in[N]$. Then $f_{ij}^*\asymp\pi_{ij}^*\asymp N^{-(\kappa_i+\kappa_j)/2}$, $s_N\gtrsim N^{-\kappa_+}$ and $K_N\lesssim N^{\kappa_+-\kappa_-}$. Thus, $s_N$ and $K_N$ capture the network sparsity and node heterogeneity, respectively. Sufficient conditions for \eqref{eq:network-panel-growth} and $K_N/N\to0$ are therefore $N^{3\kappa_+-2\kappa_-}L_{NT}/T\to0$ and $N^{\kappa_+-\kappa_--1}\to0$. When $\kappa_+=\kappa_-=\kappa$, we have $s_N\asymp N^{-\kappa}$ and $K_N\asymp1$. These conditions reduce to $s_N\gg L_{NT}/T$, since $K_N/N\to0$ holds automatically. When $\kappa_-=0$, sufficient conditions are $N^{\kappa_+}\ll (T/L_{NT})^{1/3}$ and $\kappa_+<1$, which give $K_N\ll\min\{(T/L_{NT})^{1/3},N\}$.

\subsection{Regression estimation and inference}
\label{sec:second-stage-theory}

We next study the asymptotic consistency and normality of the regression estimator.  For each $t\in[T]$ and $i\in[N]$, define $\bm S_t^*=\bm W_t^*\bm Y_{t-1}$ and $\bm z_{t,i}^*=(1,\bm x_{t,i}^\top,S_{t,i}^*,y_{t-1,i})^\top$. Stacking the regressor rows gives $\bm Z^*\in\mathbb R^{NT\times(p+3)}$. More assumptions are made.

\begin{assumption}
\label{assump:response-mechanism}
For fixed constants $c,\ C>0$, $\sup_{t\geq1,i}\|\bm x_{t,i}\|_2\leq C$, $\|\bm Y_0\|_\infty\leq C$, $|\mu^*|+\|\bm\gamma^*\|_2\leq C$ and $|\eta_0^*|+|\eta_1^*|\leq1-c$.
\end{assumption}

\begin{assumption}
\label{assump:innovations}
The noises $\epsilon_{t,i}$, $t\in[T]$, $i\in[N]$, are independent and identically distributed, have mean zero, variance $\sigma_\epsilon^2>0$ and are independent of the entire network process. Moreover, 
\begin{equation}
\label{eq:innovation-subgaussian-bound}
\sup_{t\geq1,\,i\in[N]}\mathbb E\exp(\lambda\epsilon_{t,i})
\leq\exp(C\lambda^2),\quad \lambda\in\mathbb R,
\end{equation}
for a constant $C>0$ independent of $N,T$.
\end{assumption}

Since $\bm W_t^*$ has nonnegative entries and unit row sums, Assumption~\ref{assump:response-mechanism} implies $\|\eta_1^*\bm I+\eta_0^*\bm W_t^*\|_\infty \leq|\eta_1^*|+|\eta_0^*|\leq1-c$. Thus the effect of the initial response contracts geometrically.  Assumption \ref{assump:innovations} imposes some conditions on the noises, which are also used in literature about network autoregression \citep{zhu2017network, zhu2020grouped}. Define the population design matrix by
\begin{equation}
\label{eq:population-design}
\overline{\bm Q}_{NT}
=\frac1{NT}\sum_{t=1}^T\mathbb E(\bm Z_t^{*\top}\bm Z_t^*),\qquad
\bm Z_t^*=(\bm z_{t,1}^*,\ldots,\bm z_{t,N}^*)^\top,
\end{equation}
where the expectation is under model \eqref{Model: DNAR} with the given initial response.

\begin{assumption}
\label{assump:population-identification}
The matrix in \eqref{eq:population-design} satisfies $\lambda_{\min}(\overline{\bm Q}_{NT})\geq c$ for a fixed $c>0$.
\end{assumption}

Assumption \ref{assump:population-identification} ensures that the time-averaged population Gram matrix remains nondegenerate. In particular, the network lag $\bm S_t^*$ must retain nonvanishing variation after accounting for the other regressors. This excludes degenerate cases such as $\bm Y_0=\bm0$, $\bm Y_t=\bm\epsilon_t$ and $\max_{t,i,j}W_{t,ij}^*\leq C/N$, for which $\lambda_{\min}(\overline{\bm Q}_{NT})\leq (NT)^{-1}\sum_{t,i}\mathbb E(S_{t,i}^*)^2=O(N^{-1})$.

Let $g_i=\sum_{j\ne i}\min\{f_{ij}^*,1-d_{ij}^*\}$ and $g_{\min}=\min_i g_i$. Writing $\bar p_{t,ij}^*=\bar p_{t,ij}(\bm\theta^*)$ and $\bar d_{t,i}^*=\sum_{j\ne i}\bar p_{t,ij}^*$, we have $\bar d_{t,i}^*\geq g_i\geq g_{\min}>0$. Define $C_N=1+\sqrt{N/g_{\min}}$, $\widehat{\bm Q}_{NT}=(NT)^{-1}\widehat{\bm Z}^{\top}\widehat{\bm Z}$ and $\widehat\sigma_\epsilon^2=(NT)^{-1}\|\bm y-\widehat{\bm Z}\widehat{\bm\beta}\|_2^2$. Consider the two sets of growth conditions
\begin{align}
\label{eq:consistency-growth}
&\frac{L_{NT}^3}{T}\to0,\quad
\frac{C_N^2L_{NT}}{NTs_N}\to0;\\
\label{eq:inference-growth}
&\frac{C_N^2}{Ns_N}\to0,\quad
\frac{C_N^2K_N^2L_{NT}^3}{Ts_N^2}\to0.
\end{align}
We have the following result for the plug-in least-squares estimator in Section~\ref{sec:regression-estimation}.

\begin{theorem}
\label{thm:regression-inference}
Suppose Assumptions \ref{assump:network-parameters}--\ref{assump:population-identification} and \eqref{eq:network-panel-growth} hold, and $K_N/N\to0$. If \eqref{eq:consistency-growth} holds, then
\begin{equation}
\label{eq:regression-consistency-rate}
\|\widehat{\bm\beta}-\bm\beta^*\|_2
=O_p\!\left(\frac1{\sqrt{NT}}+
\frac{C_N\sqrt{L_{NT}}}{\sqrt{NTs_N}}\right).
\end{equation}
Moreover, if \eqref{eq:inference-growth} holds, then
\begin{align}
\label{eq:regression-consistency-normality}
\|\widehat{\bm\beta}-\bm\beta^*\|_2=O_p((NT)^{-1/2}),\quad
\widehat\sigma_\epsilon^{-1}\widehat{\bm Q}_{NT}^{1/2}\sqrt{NT}(\widehat{\bm\beta}-\bm\beta^*)\xrightarrow{d}N(\bm0,\bm I_{p+3}).
\end{align}
\end{theorem}

Theorem \ref{thm:regression-inference} establishes consistency under \eqref{eq:consistency-growth} and the classical root-$NT$ rate \citep{zhu2017network} and joint asymptotic normality under \eqref{eq:inference-growth}. The growth conditions in \eqref{eq:inference-growth} imply \eqref{eq:network-panel-growth}, $K_N/N\to0$, and \eqref{eq:consistency-growth}. If both formation and dissolution probabilities are uniformly bounded away from zero and one, then $s_N\asymp1$, $K_N=O(1)$, and $g_{\min}\asymp N$. The first condition in \eqref{eq:inference-growth} then holds automatically as $N\to\infty$, and the remaining requirement is $L_{NT}^3/T\to0$. 

For sparse networks, let $f_{ij}^*\asymp\varrho_N\to0$ and $c\leq d_{ij}^*\leq1-c$ uniformly over $i<j$ for some fixed $c\in(0,1/2)$, then $s_N\asymp\varrho_N$, $K_N=O(1)$, and $g_{\min}\asymp N\varrho_N$. Sufficient growth conditions become $(N\varrho_N^2)^{-1}\to0$ and $L_{NT}^3(T\varrho_N^3)^{-1}\to0$. For $\varrho_N=N^{-\kappa}$, $0<\kappa<1/2$, taking $T=N^a$ with any fixed $a>3\kappa$ satisfies these conditions. In the heterogeneous example after Theorem \ref{prop:local-network}, we have $s_N\gtrsim N^{-\kappa_+}$, $K_N\lesssim N^{\kappa_+-\kappa_-}$, $g_{\min}\gtrsim N^{1-\kappa_+}$, and hence $C_N^2\lesssim N^{\kappa_+}$. Consequently,
\[
\frac{C_N^2}{Ns_N}\lesssim N^{-1+2\kappa_+},\quad
\frac{C_N^2K_N^2L_{NT}^3}{Ts_N^2}\lesssim\frac{N^{5\kappa_+-2\kappa_-}L_{NT}^3}{T}.
\]
Thus, for $0\leq\kappa_-\leq\kappa_+<1/2$, taking $T=N^a$ with any fixed $a>5\kappa_+-2\kappa_-$ satisfies \eqref{eq:inference-growth}. Under these sufficient conditions, the contribution of network estimation error to the regression estimator is negligible at the $\sqrt{NT}$ scale, enabling asymptotically valid inference based on the plug-in least squares estimator without additional bias or variance corrections for network parameter estimation.

\section{Simulation studies}
\label{sec:simulation}

In this section, we evaluate the numerical performance of the proposed method, denoted by DNAR, through simulation studies and compare it with NAR \citep{zhu2017network}, ENAR \citep{chang2026embedding}, and CNAR \citep{chen2023community}. We adapt the comparison methods to the dynamic-network setting. Specifically, NAR replaces $\bm W_t$ in \eqref{Model: DNAR} by $\bm R_t=(R_{t,ij})$, where $R_{t,ij}=a_{t-1,ij}/\sum_{\ell\ne i}a_{t-1,i\ell}$, with $R_{t,ij}=0$ when the denominator is zero. ENAR replaces $\bm W_t$ by $\bm D_{t-1}^{-1/2}\bm A_{t-1}\bm D_{t-1}^{-1/2}$ and adds $\bm E\bm\alpha$ to the regression, where $\bm D_t=\operatorname{diag}(\bm A_t\bm1_N)$. CNAR replaces $\eta_0\bm W_t\bm Y_{t-1}$ by $\bm E\bm B\bm E^\top\bm Y_{t-1}$, with $\bm B\in\mathbb R^{3\times3}$ estimated by least squares. For both methods, $\bm E$ contains the eigenvectors corresponding to the three largest absolute eigenvalues of the average observed adjacency matrix. We examine estimation under varying sparsity, heterogeneity and response-model misspecification, and inference as $N$ and $T$ vary.	

\subsection{Estimation performance}

We fit all methods on observations at times $0,\ldots,T$ and predict responses at $T+1$, using the observed $\bm A_T$ and $\bm Y_T$. Let $\bm m_{T+1}^*=\mathbb E(\bm Y_{T+1}\mid\bm A_0,\ldots,\bm A_T,\bm Y_0,\ldots,\bm Y_T)$ under the data-generating model, and let $\widehat{\bm m}_{T+1}$ be the corresponding prediction from a fitted method. We evaluate each method by
\[
\operatorname{RelMSE}
=\frac{\|\widehat{\bm m}_{T+1}-\bm m_{T+1}^*\|_2^2}{\|\bm m_{T+1}^*\|_2^2},
\]
which measures the relative squared error of the estimated conditional mean at time $T+1$. 

We first propose a common data-generating setting, then modify it in different aspects for different purposes. Let $p=r=2$. For each $i\in[N]$, let $\phi_i=2\pi(i-1)/N$, then the  network parameters are $\bm u_i^*=0.8(\cos\phi_i,\sin\phi_i)^\top$, $\bm v_i^*=0.35(\cos2\phi_i,\sin2\phi_i)^\top$, $a_i^*=\alpha+\delta\sin5\phi_i$ and $b_i^*=0$. This construction satisfies $\bm 1^\top\bm U^*=\bm 1^\top\bm V^*=\bm 0^\top$ when $N\ge 3$. We generate $\bm A_0$ from the independent stationary edge distributions and then generate the transitions according to \eqref{Model: DN}. Set $\bm Y_0=\bm0$, $\bm x_{t,i}=(\cos(\phi_i-t/6),\sin(3\phi_i+t/9))^\top$, and generate the responses from \eqref{Model: DNAR} with $\mu^*=0.2$, $\bm\gamma^*=(0.8,-0.5)^\top$, $\eta_0^*=0.35$, $\eta_1^*=0.25$, and independent $\epsilon_{t,i}\sim N(0,1)$. 

\noindent\textbf{Example 1:} Let $\delta=0$ and choose $\alpha$ so that $s_N\in\{0.008,0.016,0.032\}$. All other quantities are as specified above. For $N=500$, the corresponding expected densities $\{N(N-1)\}^{-1}\sum_{i\ne j}\pi_{ij}^*$ are approximately $0.066$, $0.124$, and $0.222$. This varies network sparsity. 

\noindent\textbf{Example 2:} Choose $(\alpha,\delta)$ so that $K_N\in\{10,20,40\}$ while keeping the expected density $\{N(N-1)\}^{-1}\sum_{i\ne j}\pi_{ij}^*$ fixed at approximately $0.123$. All remaining parameters are unchanged. This varies the network heterogeneity.

\noindent\textbf{Example 3:} Generate the network as in Example 1 with $s_N=0.016$, and replace $\bm W_t^*$ in the response equation by $\bm M_t(\lambda)=(1-\lambda)\bm W_t^*+\lambda\bm R_t$ with $\lambda\in\{0.25,0.5,0.75\}$. This design examines increasing departures from the proposed DNAR model.

We use $N=500$ and $T=30$ in Examples 1--3, with 100 independent replications per setting. Tables~\ref{tab:sim-sparsity}--\ref{tab:sim-misspecification} report the mean RelMSE and its Monte Carlo standard error separately for the three examples.

\begin{table}[!htb]
\centering
\caption{Mean RelMSE at $T+1$ multiplied by $10^3$, with Monte Carlo standard errors in parentheses, over 100 replications for Example 1. The best performer is boldfaced.}
\label{tab:sim-sparsity}
\begin{tabular}{rrrrr}
\toprule
$s_N$ & DNAR & NAR & ENAR & CNAR \\
\midrule
0.008 & \textbf{0.305} (0.0183) & 0.532 (0.0311) & 0.772 (0.0394) & 2.23 (0.0743) \\
0.016 & \textbf{0.278} (0.0171) & 0.522 (0.0283) & 0.729 (0.0357) & 1.55 (0.0752) \\
0.032 & \textbf{0.262} (0.0170) & 0.503 (0.0225) & 0.702 (0.0309) & 1.23 (0.0762) \\
\bottomrule
\end{tabular}
\end{table}
\begin{table}[!htb]
\centering
\caption{Mean RelMSE at $T+1$ multiplied by $10^3$, with Monte Carlo standard errors in parentheses, over 100 replications for Example 2. The best performer is boldfaced.}
\label{tab:sim-heterogeneity}
\begin{tabular}{rrrrr}
\toprule
$K_N$ & DNAR & NAR & ENAR & CNAR \\
\midrule
10 & \textbf{0.284} (0.0205) & 0.531 (0.0320) & 0.767 (0.0406) & 2.03 (0.0818) \\
20 & \textbf{0.286} (0.0201) & 0.537 (0.0311) & 0.830 (0.0403) & 2.40 (0.111) \\
40 & \textbf{0.291} (0.0204) & 0.551 (0.0303) & 0.945 (0.0407) & 2.60 (0.130) \\
\bottomrule
\end{tabular}
\end{table}
\begin{table}[!htb]
\centering
\caption{Mean RelMSE at $T+1$ multiplied by $10^3$, with Monte Carlo standard errors in parentheses, over 100 replications for Example 3. The best performer is boldfaced.}
\label{tab:sim-misspecification}
\begin{tabular}{rrrrr}
\toprule
$\lambda$ & DNAR & NAR & ENAR & CNAR \\
\midrule
0.25 & \textbf{0.311} (0.0179) & 0.405 (0.0240) & 0.663 (0.0318) & 1.94 (0.0746) \\
0.50 & 0.436 (0.0189) & \textbf{0.324} (0.0209) & 0.599 (0.0299) & 2.43 (0.0751) \\
0.75 & 0.644 (0.0210) & \textbf{0.277} (0.0187) & 0.572 (0.0291) & 3.03 (0.0761) \\
\bottomrule
\end{tabular}
\end{table}

It is clear that the proposed DNAR model has the smallest mean RelMSE in all six settings of Examples 1 and 2. In Example 1, DNAR's mean RelMSE decreases as $s_N$ increases. In Example 2, it increases slightly as $K_N$ increases. These are consistent with the results in Theorems \ref{thm:network-parameters} and \ref{thm:regression-inference}. In Example 3, DNAR has the smallest mean RelMSE at $\lambda=0.25$. As $\lambda$ increases, $\bm M_t(\lambda)$ approaches $\bm R_t$, bringing the data-generating model closer to NAR. Consistent with this, NAR achieves the smallest mean RelMSE at $\lambda=0.5$ and $0.75$. At $\lambda\in\{0.5,0.75\}$, DNAR performs comparably to ENAR and continues to outperform CNAR. These three simulation examples illustrate the favorable estimation performance of DNAR and its robustness to moderate model misspecification.

\subsection{Inference performance}

We use the data-generating scheme in Example 2 with $K_N=20$ and consider $(N,T)\in\{500, 800\}\times\{30,50,100\}$. The algorithm settings are the same as in Examples 1--3. To assess inference for the entire parameter vector, we construct the joint 95\% confidence region following from Theorem~\ref{thm:regression-inference}:
\[
\mathcal C_{0.95}=\left\{\bm\beta\in\mathbb R^{p+3}:
\frac{NT}{\widehat\sigma_\epsilon^2}
(\widehat{\bm\beta}-\bm\beta)^\top\widehat{\bm Q}_{NT}
(\widehat{\bm\beta}-\bm\beta)
\leq\chi^2_{p+3,0.95}\right\},
\]
where $p+3=5$ and $\chi^2_{5,0.95}\approx11.0705$. 
To assess the effect of network estimation on regression inference, we compare DNAR with an Oracle estimator that uses $\bm W_t^*$ in place of $\widehat{\bm W}_t$.

For each setting, we perform $R=2000$ independent replications. Let $\overline{\widehat{\bm\beta}}=R^{-1}\sum_{r=1}^R\widehat{\bm\beta}^{(r)}$ denote the mean estimate across replications, and define
\[
\mathrm{Bias}=\left\|\overline{\widehat{\bm\beta}}-\bm\beta^*\right\|_2, \quad \mathrm{SD}=\left\{\frac{1}{R-1}\sum_{r=1}^R\left\|\widehat{\bm\beta}^{(r)}-\overline{\widehat{\bm\beta}}\right\|_2^2\right\}^{1/2}.
\]
Table~\ref{tab:sim-inference} reports the empirical joint coverage probability of $\mathcal C_{0.95}$, together with Bias and SD, for DNAR and Oracle.

\begin{table}[!htb]
\centering
\caption{The empirical joint coverage probability (JCP) of $\mathcal C_{0.95}$, together with Bias and SD, for DNAR and Oracle.}
\label{tab:sim-inference}
\begin{tabular}{rrcccc}
\toprule
 & & \multicolumn{2}{c}{DNAR} & \multicolumn{2}{c}{Oracle} \\
\cmidrule(lr){3-4}\cmidrule(lr){5-6}
$N$ & $T$ & JCP & Bias (SD) & JCP & Bias (SD) \\
\midrule
\multirow{3}{*}{500} & 30 & 0.938 & 0.0172 (0.0647) & 0.944 & 0.0113 (0.0651) \\
 & 50 & 0.944 & 0.0119 (0.0541) & 0.944 & 0.0074 (0.0544) \\
 & 100 & 0.946 & 0.0079 (0.0428) & 0.946 & 0.0050 (0.0430) \\
\midrule
\multirow{3}{*}{800} & 30 & 0.953 & 0.0115 (0.0536) & 0.953 & 0.0073 (0.0538) \\
 & 50 & 0.954 & 0.0111 (0.0476) & 0.956 & 0.0079 (0.0478) \\
 & 100 & 0.951 & 0.0066 (0.0381) & 0.955 & 0.0046 (0.0381) \\
\bottomrule
\end{tabular}
\end{table}

For $N=500$, DNAR's joint coverage increases from $0.938$ to $0.946$ as $T$ increases. Oracle's joint coverage ranges from $0.944$ to $0.946$. For $N=800$, joint coverage is close to the nominal $0.95$, ranging from $0.951$ to $0.954$ for DNAR and from $0.953$ to $0.956$ for Oracle. As shown in Table~\ref{tab:sim-inference}, joint coverage is generally closer to the nominal 95\% level for larger $N$ and $T$, while Bias and SD decrease in most cases. These results provide numerical support for Theorem~\ref{thm:regression-inference}.

\section{Human mobility networks and COVID-19 cases}
\label{sec:empirical}

We now apply DNAR and competing methods to weekly human mobility networks and reported COVID-19 cases in the United States. We consider a nationwide sample and a Virginia sample, using the same data construction, prediction procedure and inference method for both.

The mobility data are obtained from the GeoDS weekly county-to-county flow dataset of \citet{kang2020multiscale}, which is constructed from anonymized mobile-device visits. \footnote{Mobility data: \url{https://github.com/GeoDS/COVID19USFlows-WeeklyFlows}.} We use 43 weeks from March 2 to December 27, 2020, indexed by $t=0,\ldots,42$. Let $F_{t,ij}$ denote the reported \texttt{visitor\_flows} from county $i$ to county $j$ in week $t$. For the full-sample analysis, we pool $F_{t,ij}+F_{t,ji}>0$ over all 43 weeks and unordered pairs of distinct counties. Let $q_{.75}$ be the empirical 75th percentile of these positive values. The weekly adjacency matrices are constructed by setting $a_{t,ij}=\mathbf 1\{F_{t,ij}+F_{t,ji}\geq q_{.75}\},\ i\ne j$, with $a_{t,ii}=0$. For prediction, the threshold is recalculated using only observations available at each prediction origin, as described below.

Table~\ref{tab:empirical-variables} describes the node-level response and covariates. Cumulative county-level case counts are obtained from The New York Times, and county populations from USAFacts.\footnote{Cases: \url{https://github.com/nytimes/covid-19-data}; Population: \href{https://static.usafacts.org/public/data/covid-19/covid_county_population_usafacts.csv}{USAFacts county population data}.} Land areas are taken from the 2019 Census Gazetteer, and median household incomes are the 2014--2018 American Community Survey estimates, accessed through IndexMundi.\footnote{Land area: \href{https://www.census.gov/geographies/reference-files/time-series/geo/gazetteer-files.2019.html}{2019 Census Gazetteer files}. Income: \href{https://www.indexmundi.com/facts/united-states/quick-facts/all-states/median-household-income}{IndexMundi Census income tables}.} Let $P_i$, $L_i$ and $H_i$ denote population, land area in square kilometers and median household income, and let $\Delta C_{t,i}$ denote the number of newly reported cases in county $i$ during week $t$.

\begin{table}[!htb]
\centering
\caption{Node-level response and covariates in the mobility network analysis.}
\label{tab:empirical-variables}
\begin{tabularx}{\textwidth}{@{}l l >{\raggedright\arraybackslash}X@{}}
\toprule
Role & Quantity & Construction \\
\midrule
Response & Weekly case rate & $10^5\Delta C_{t,i}/P_i$: weekly reported new cases per $10^5$ residents. \\
Covariate & Population density & $P_i/L_i$: residents per square kilometer of land. \\
Covariate & Within-county flow & $F_{t-1,ii}$: reported visits within county $i$ in week $t-1$. \\
Covariate & Household income & $H_i$: median annual household income. \\
\bottomrule
\end{tabularx}
\end{table}

After matching the mobility data with the response and covariates and excluding incomplete records, we retain $N=3101$ nodes nationwide and $N=132$ in Virginia. The resulting average network densities are $0.021$ and $0.121$, respectively. Since $\Delta C_{t,i}$ can be zero, or negative due to data revisions, we transform the response and covariates as follows:
\begin{align*}
y_{t,i}=\log\!\left(\frac{10^5\Delta C_{t,i}}{P_i}+\sqrt{1+\left(\frac{10^5\Delta C_{t,i}}{P_i}\right)^2}\right),\ \widetilde{\bm x}_{t,i}=\bigl(\log(P_i/L_i),\log(1+F_{t-1,ii}),\log H_i\bigr)^\top.
\end{align*}
We standardize each covariate across nodes and training weeks to have mean zero and unit variance, denoting the resulting vector by $\bm x_{t,i}$. Prediction uses the mean and standard deviation from the corresponding historical training window; full-sample inference uses all 42 response transitions.

\subsection{Prediction performance}

Following \citet{li2020networkcv,zhang2022joint}, we select $r\in\{2,3,4,5\}$ using only the initial 30 weeks, $t=0,\ldots,29$, with the network threshold computed from these weeks. We obtain preliminary fits by centered gradient descent on three random 80/20 training--validation splits of node pairs, keeping each pair's entire 30-week trajectory together. Minimizing the average validation mean squared error of edge predictions conditional on observed preceding states selects $r=2$ in both samples, which we keep fixed at all prediction origins.

For each prediction origin $\tau\in\mathcal O=\{29,\ldots,38\}$, we use observations through week $\tau$ to predict the next four weeks. Let $q_{.75,\tau}$ be the 75th percentile of positive $F_{t,ij}+F_{t,ji}$ over $0\leq t\leq\tau$ and $i<j$. We reconstruct all networks in this window using $q_{.75,\tau}$, estimate the network parameters by Algorithm~\ref{alg:network}, and estimate the regression coefficients using response transitions $t=1,\ldots,\tau$ by Algorithm~\ref{alg:regression}. For DNAR, the observed $\bm A_\tau$ determines $\widehat{\bm W}_{\tau+1}$ and the first response prediction. For subsequent horizons, we generate future networks recursively from the fitted formation and dissolution probabilities and calculate $\widehat{\bm W}_{\tau+h}$ from the preceding simulated network. We repeat this procedure 400 times, keeping the fitted parameters fixed. For each county and forecast week, the final prediction is the average of the 400 predicted responses. 

We compare DNAR with NAR, ENAR and CNAR from Section~\ref{sec:simulation}. We also include WNAR, which replaces $\bm W_t$ in \eqref{Model: DNAR} by $\bm R^F_t$, where $R^F_{t,ij}=(F_{t-1,ij}+F_{t-1,ji})/\sum_{k\ne i}(F_{t-1,ik}+F_{t-1,ki})$ for $j\ne i$, with zero diagonal and zero rows when the denominator vanishes. Moreover, we have three benchmark methods: ARX omits the network term, Persistence uses $y_{\tau,i}$ at all four horizons, and Historical mean uses each county's mean response through week $\tau$. For method $m$, define
\begin{equation*}
\operatorname{MSPE}_m
=\frac{1}{4N|\mathcal O|}\sum_{\tau\in\mathcal O}\sum_{h=1}^4\sum_{i=1}^N
\bigl(\widehat y^{(m)}_{\tau+h\mid\tau,i}-y_{\tau+h,i}\bigr)^2,
\quad
\operatorname{RelMSPE}_m=\frac{\operatorname{MSPE}_m}{\operatorname{MSPE}_{\mathrm{Persistence}}},
\end{equation*}
where $\widehat y^{(\mathrm{Persistence})}_{\tau+h\mid\tau,i}=y_{\tau,i}$. A RelMSPE below one indicates improvement over persistence.

\begin{table}[!htb]
\centering
\caption{Four-week RelMSPE using historical network data for the nationwide and Virginia samples. The smallest error in each column is boldfaced.}
\label{tab:empirical-prediction}
\begin{tabular}{ccc}
\toprule
Method & Nationwide & Virginia \\
\midrule
DNAR & \textbf{0.777} & \textbf{0.596} \\
NAR & 0.788 & 0.676 \\
ENAR & 1.369 & 0.944 \\
CNAR & 1.626 & 1.165 \\
WNAR & 0.805 & 0.645 \\
ARX & 1.662 & 1.225 \\
Persistence & 1.000 & 1.000 \\
Historical mean & 4.943 & 2.797 \\
\bottomrule
\end{tabular}
\end{table}

Table~\ref{tab:empirical-prediction} shows that DNAR has the smallest prediction error among the eight methods reported in both samples. Relative to persistence, its MSPE decreases by 22.3\% nationwide and 40.4\% in Virginia. DNAR reduces the error of NAR by 1.46\% and 11.8\%, and that of WNAR by 3.49\% and 7.59\%, respectively. NAR is the closest competitor nationwide, whereas WNAR is the closest in Virginia. ARX is less accurate than Persistence in both samples, suggesting that the network lag contributes useful predictive information beyond the observed covariates and own-response lag. CNAR and Historical mean are also less accurate than Persistence in both samples, whereas ENAR improves slightly on Persistence in Virginia. The larger relative improvement in Virginia is compatible with the following conjecture: when a denser network provides more information about edge transitions, more accurate network estimation may improve the estimated regression weights and coefficients, and hence reduce prediction error. This is also consistent with results in Theorems~\ref{thm:network-parameters} and \ref{thm:regression-inference}.

\subsection{Regression inference}

For regression inference, we use all 43 networks and 42 response transitions in each sample. Applying the same dimension-selection procedure to the full sample also selects $r=2$ in both samples. Using the variance formula in Theorem~\ref{thm:regression-inference}, we compute nominal standard errors and $p$-values as
\begin{equation*}
\widehat{\operatorname{Var}}(\widehat{\bm\beta})
=\widehat\sigma_\epsilon^2(\widehat{\bm Z}^{\top}\widehat{\bm Z})^{-1},\quad
\widehat\sigma_\epsilon^2=\frac{\|\bm y-\widehat{\bm Z}\widehat{\bm\beta}\|_2^2}{42N},\quad
p_j=2\!\left\{1-\Phi\!\left(\frac{|\widehat\beta_j|}{\widehat{\mathrm{SE}}(\widehat\beta_j)}\right)\right\},
\end{equation*}
where $\Phi$ is the standard normal distribution function and $p_j$ tests $H_{0j}:\beta_j=0$. Table~\ref{tab:empirical-inference} reports the coefficient estimates, nominal standard errors and corresponding $p$-values.

\begin{table}[!htb]
\centering
\caption{DNAR regression estimates for the nationwide and Virginia samples. }
\label{tab:empirical-inference}
\begin{tabular}{lrrrrrr}
\toprule
& \multicolumn{3}{c}{Nationwide} & \multicolumn{3}{c}{Virginia} \\
\cmidrule(lr){2-4}\cmidrule(lr){5-7}
Variable & Estimate & SE & $p$-value & Estimate & SE & $p$-value \\
\midrule
Intercept & $-0.0359$ & 0.0100 & $<0.001$ & $0.301$ & 0.0466 & $<0.001$ \\
Population density & $0.0763$ & 0.00630 & $<0.001$ & $0.0985$ & 0.0185 & $<0.001$ \\
Within-county flow & $0.204$ & 0.00638 & $<0.001$ & $0.198$ & 0.0194 & $<0.001$ \\
Household income & $-0.0632$ & 0.00375 & $<0.001$ & $-0.136$ & 0.0178 & $<0.001$ \\
Network effect $\eta_0$ & $0.566$ & 0.00355 & $<0.001$ & $0.598$ & 0.0170 & $<0.001$ \\
Own-response lag $\eta_1$ & $0.431$ & 0.00260 & $<0.001$ & $0.341$ & 0.0131 & $<0.001$ \\
\bottomrule
\end{tabular}
\end{table}

The network-effect estimates are positive and statistically significant in both samples, indicating positive conditional association between a county's current response and the probability-weighted lagged responses of other counties. This association is consistent with the possibility that more travel between a county and other counties with more new cases may make it easier for the disease to spread across county borders. The positive own-response lag coefficients indicate that higher reported case incidence in the preceding week is associated with higher incidence in the current week. The three covariates also have consistent signs across the samples. Population density and lagged within-county mobility are positively associated with reported case incidence, whereas household income is negatively associated with it. Higher population density and more within-county travel may increase contact between people and create more opportunities for transmission. Higher household income may be associated with better access to protective resources, which could reduce exposure to infection. Consistent with the scope of our analysis, these estimates describe conditional associations rather than structural causal effects.

\section{Summary}
\label{sec:summary}

We propose a dynamic network autoregressive model in which normalized conditional connection probabilities determine the network-response term. Separate latent-space models describe edge formation and dissolution, allowing node heterogeneity and pair-specific affinities to influence the evolution of the network. Conditional likelihood estimation of the network is followed by plug-in least-squares estimation of the response model. Under suitable conditions, we establish convergence of the network estimation algorithm, average and maximum-node error bounds for its output, and consistency of the plug-in regression estimator. Under the growth conditions in \eqref{eq:inference-growth}, the regression estimator attains the root-$NT$ rate and admits feasible joint asymptotic inference. 

The simulations illustrate estimation performance across different sparsity and heterogeneity levels, robustness to response-model misspecification, and the finite-sample behavior of joint inference. The nationwide and Virginia analyses show how mobility networks can be incorporated into prediction from historical observations and regression for reported case incidence. Further work could allow the latent network parameters to change over time and accommodate dependence among edge transitions.

\section*{Acknowledgment}

Jingnan Zhang's research is supported in part by National Key R$\&$D Program of China (2024YFA1012200) and NSFC-12301388, Bo Zhang's research is supported in part by National Key R\&D Program of China (2022YFA1008000), NSFC-12001517, NSFC-72091212, the Double
First-Class Initiative Research Fund (YD2040002005) and the Fundamental Research Funds
for the Central Universities WK2040000026 \& WK2040000027, Xueqin Wang's research is supported in part by NSFC-12231017 and NSFC-72171216.

\bibliography{DNAR}
\end{document}